\pdfoutput=1
\documentclass[10pt,twocolumn,letterpaper]{article}

\usepackage{unboundrun}

\usepackage{xspace}

\usepackage{multirow}
\usepackage{pifont}
\usepackage{bm}
\newcommand{\ours}{UnboundRun\xspace}

\newcommand{\bench}{Parkour-Style100\xspace}

\newcommand{\revisit}{Parkour-Revisit\xspace}

\usepackage{capt-of}

\usepackage{microtype}
\definecolor{linkblue}{rgb}{0.10,0.30,0.55}
\usepackage[breaklinks,colorlinks,allcolors=linkblue]{hyperref}

\title{\ours: Real-Time Endless Parkour Worlds with \\3D Visibility-Guided Memory}

\author{Xiyao Deng$^{1,2,\dagger}$\qquad Zhiyang Deng$^{1,2,\dagger}$\qquad Xingyi Yang$^{3,*}$\qquad Yeying Jin$^{1,2,*,\ddagger}$\\[0.35em]
{\normalsize $^{1}$Tencent\qquad $^{2}$National University of Singapore\qquad $^{3}$The Hong Kong Polytechnic University}\\[0.2em]
{\small Project Page: \href{https://yeyinglab.github.io/UnboundRun/}{\texttt{yeyinglab.github.io/UnboundRun}}\qquad Code: \href{https://github.com/YeyingLab/UnboundRun}{\texttt{github.com/YeyingLab/UnboundRun}}}}

\begin{document}
\twocolumn[{%
\renewcommand\twocolumn[1][]{#1}%
\maketitle
\begin{abstract}
Playable generative worlds must preserve the appearance of previously rendered surfaces across long-horizon revisits during real-time exploration—a capability we call \emph{interactive appearance persistence}. Evaluating this capability under real-time interaction requires trajectories that combine rapid, controllable actions with nonlinear motion and long intervals between visits. Benchmarks based on passive video, short rollouts, or gradual camera motion capture only part of this setting. To generate these conditions reproducibly, we construct a procedural parkour environment that lets us vary scene layouts, control routes, and replay them with exact geometry. We use it to build Parkour-Revisit for geometry-aligned evaluation and UnboundRun-Pairs for synchronized whitebox--RGB supervision. We address this task with \ours, a real-time world model that combines agent-guided course extension with a two-step causal renderer conditioned on whitebox observations and a style frame. Its training-free \emph{3D visibility-guided memory} uses exact engine geometry to retrieve historical key--value entries according to occlusion-aware surface visibility and restricts attention within those entries to tokens corresponding to currently visible surfaces. On Parkour-Revisit, \ours reduces revisit LPIPS from 0.380 with FIFO-19 to 0.314 with the renderer and active-history budget held fixed. The full pipeline achieves 40\,FPS at $832{\times}480$ on three GPUs.
\end{abstract}

\begin{center}
  \centering
  \includegraphics[width=\linewidth]{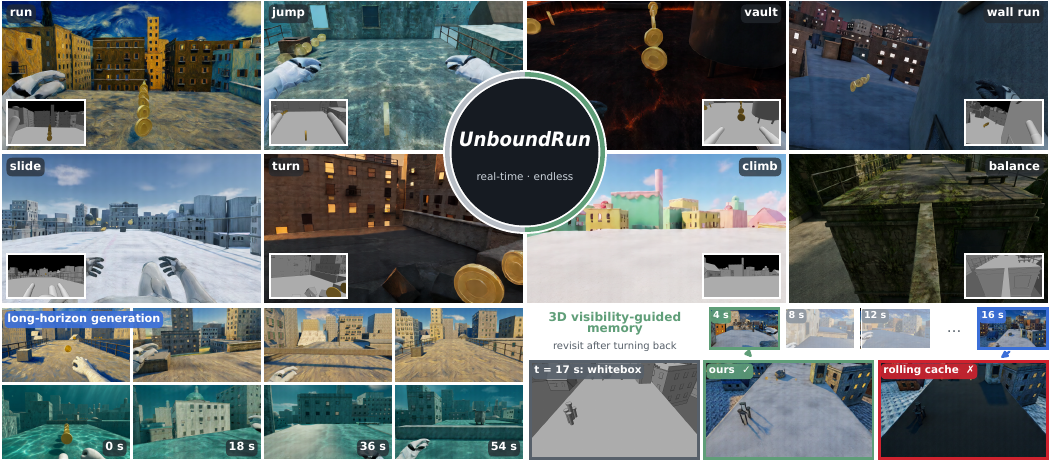}
  \captionof{figure}{\ours renders an endless, procedurally extended parkour world from a whitebox stream and one style frame in real time. Top: our output for eight moves in eight styles (inset: the whitebox input). Bottom left: two 56\,s runs, sampled every 18\,s. Bottom right: after the runner turns back at 17\,s, the roof first seen at 4\,s comes back into view; the rolling cache only holds the recent window and repaints it, while 3D visibility-guided memory retrieves the first visit using engine-derived visibility.}
  \label{fig:teaser}
\end{center}
\vspace{0.2em}
}]

\begingroup
\renewcommand{\thefootnote}{}
\footnotetext{$^{\dagger}$Work done during internships at Tencent, supervised by Yeying Jin.\quad $^{*}$Corresponding authors.\quad $^{\ddagger}$Project Lead.}
\endgroup
\section{Introduction}
\label{sec:intro}

Recent advances in causal video generation are bringing generative worlds closer to real-time play~\cite{valevski2024gamengen,yin2025causvid,huang2025selfforcing,sun2025worldplay}. As players explore a world and return to previously visited places, the model must preserve the appearance it assigned to surfaces on earlier visits. We call this requirement \emph{interactive appearance persistence}. Engine-conditioned renderers can follow scene geometry and motion~\cite{lin2026alayaflash,fang2026solarrenderer,zhan2026magpie}, but preserving the appearance of a surface requires recovering information from earlier views that may have left the renderer's local context.

General video benchmarks such as VBench~\cite{huang2024vbench}
measure visual quality and temporal consistency.
WorldPlay~\cite{sun2025worldplay} compares corresponding frames
along outgoing and return paths.
Closing the Loop~\cite{closetheloop2026} evaluates mined
navigation loops and panorama-based rotation and zoom revisits.
LoopBench from WorldTrace~\cite{worldtrace2026} varies revisit
topology, duration, orientation, and repetition.
We complement these settings with procedurally generated,
replayable parkour routes combining rapid viewpoint changes,
occlusion, and delayed revisits. Exact engine geometry aligns
co-visible static surfaces across views, enabling appearance
comparisons even when camera poses differ.

We use first-person parkour to construct these conditions. Jumps and sharp turns induce rapid viewpoint changes, while detours and occluders allow previously seen surfaces to reappear after long gaps. A procedural engine lets us vary layouts, specify revisit patterns, and replay the same routes across methods. We introduce \emph{Parkour-Revisit}, a benchmark of 90 engine-generated routes lasting 30--56\,s. Its 70 revisiting routes cover loops, reversals, occlusion, and distant landmarks, and its 20 forward-only routes serve as controls for continuous traversal. We use engine geometry to align observations and measure appearance consistency on co-visible static regions. Synchronized replay in the whitebox renderer and Unreal Engine also yields \emph{UnboundRun-Pairs}, a dataset of whitebox--RGB videos for training.

These revisits place two demands on the renderer's memory. It must find relevant observations after a rolling cache would have evicted them, and it must identify which parts of those observations correspond to surfaces visible now. Existing memory methods retrieve views by camera pose~\cite{worldkv2026}, compress history into persistent slots~\cite{worldtrace2026}, or combine pose retrieval with depth-reprojection attention biases~\cite{closetheloop2026}. Under occlusion, nearby cameras can observe different surfaces, and even a relevant historical view can contain many tokens unrelated to the current observation.

We address this setting with \ours (\cref{fig:teaser}), a real-time world model that combines agent-guided, engine-validated course extension with a two-step causal renderer conditioned on whitebox observations and a single style frame. Its training-free \emph{3D visibility-guided memory} uses exact engine geometry to determine which previously rendered surfaces are visible in the current block. Within a fixed active-history budget, the same visibility signal guides retrieval of historical key--value entries and restricts attention within those entries to the corresponding visible tokens.

On the 70 revisiting routes, \ours achieves an LPIPS of 0.314, compared with 0.380 for FIFO-19 and 0.329 for our reimplementation of Closing the Loop, with the renderer and active-history budget held fixed (\cref{tab:main}). In an interactive browser deployment, the full pipeline with visibility-guided memory enabled achieves 40\,FPS at $832{\times}480$ on three GPUs.

Our contributions are threefold.
\begin{itemize}[leftmargin=*,itemsep=1pt,topsep=2pt]
  \item We present \ours, a real-time generative world model for first-person parkour that combines agent-guided, engine-validated course extension with a two-step causal renderer conditioned on whitebox observations and a single style frame.
  \item We introduce \emph{3D visibility-guided memory}, a training-free mechanism that uses exact engine geometry to jointly control historical KV retrieval and token access through occlusion-aware surface visibility.
  \item To study \emph{interactive appearance persistence}, we introduce Parkour-Revisit, a benchmark that uses controlled parkour trajectories to evaluate appearance consistency on geometrically aligned surface regions across long-horizon revisits; UnboundRun-Pairs, a dataset of pixel-aligned whitebox--RGB videos for renderer training.
\end{itemize}
\section{Related Work}
\label{sec:related}

\paragraph{Video world models.}
Interactive video world models generate observations in response to actions, enabling exploration in learned environments~\cite{valevski2024gamengen,bruce2024genie,he2025matrixgame2}.
Efficient causal video generation provides a foundation for their deployment.
CausVid~\cite{yin2025causvid} distills bidirectional video diffusion into a few-step autoregressive generator, while Self Forcing~\cite{huang2025selfforcing} reduces the training--inference mismatch by training on self-generated rollouts.
LongLive~\cite{yang2025longlive} supports long streaming generation through long-video training, short-window attention, and cache updates for changing prompts.
Causal Forcing++~\cite{zhao2026causalforcingpp} initializes few-step autoregressive students through causal consistency distillation, followed by distribution-matching training.
Our renderer follows the Causal Forcing++ training pipeline and adapts it to whitebox-conditioned video generation, while a game engine maintains world state and executes actions.

\paragraph{Engine-driven generative rendering.}
Generative renderers synthesize appearance from structural observations while an engine controls geometry and motion.
Conditioning interfaces range from depth and semantic maps in general video models~\cite{jiang2025vace,nvidia2025cosmostransfer} to untextured whitebox observations and material-aware G-buffers.
AlayaRenderer-Flash~\cite{lin2026alayaflash} combines G-buffer conditioning with few-step autoregressive generation and lightweight distilled codecs.
SolarRenderer~\cite{fang2026solarrenderer} supports diverse structural representations and provides a block-causal streaming variant.
Magpie~\cite{zhan2026magpie} separates engine-controlled gameplay from whitebox-conditioned visual generation, using a style frame and text for initialization and camera information for historical retrieval.
Building on this engine--renderer separation, \ours focuses on continuous first-person parkour, combining agent-guided, engine-validated course extension with 3D visibility-guided memory for consistent revisits.

\paragraph{Memory for persistent generative worlds.}
Long rollouts require access to observations outside the local attention window.
WorldMem~\cite{xiao2025worldmem} retrieves past observations and incorporates them through learned state-aware memory attention.
GEN3C~\cite{ren2025gen3c} maintains a 3D cache of past observations and conditions video generation on its renderings from new viewpoints.
Training-free approaches instead reuse existing KV representations.
WorldKV~\cite{worldkv2026} retrieves evicted chunks through camera or action correspondence and compresses redundant tokens using key similarity.
WorldTrace~\cite{worldtrace2026} maintains memory access through in-range virtual temporal positions, with Field aggregating historical summaries and Landmark preserving selected scene traces.
Closing the Loop~\cite{closetheloop2026} retrieves historical chunks by camera pose and uses depth reprojection to apply query-dependent Gaussian attention biases.
Its source-depth visibility test disables the geometric bias for occluded correspondences, leaving ordinary attention available.
Our 3D visibility-guided memory uses exact engine geometry to rank historical entries by the fraction of tokens corresponding to static surfaces visible in the current block.
Within retrieved entries, tokens failing this visibility test are masked out of attention, while recent context remains fully accessible.

\section{Method}
\label{sec:method}

\subsection{Problem Formulation}
\label{sec:method:overview}

We study real-time, engine-controlled first-person parkour generation.
Given player actions, optional course instructions, and a style frame $I_0$, the system generates RGB video that follows engine geometry and motion while preserving appearance across revisits.
At frame $t$, the engine provides a whitebox observation $W_t$ and geometry $G_t=(D_t,N_t,S_t,C_t)$: depth, world-space normals, semantic labels, and camera parameters.

Generation proceeds in four-frame blocks $\mathcal T_k=\{4k-3,\ldots,4k\}$, $k\geq1$.
Let $c_k$ and $z_k$ denote the encoded whitebox condition and RGB latent for block $k$.
Given previously committed KV entries $\mathcal B_{<k}$ and engine geometry, a memory controller assembles a bounded active context $\mathcal H_k$ containing historical entries and their attention mask:
\begin{equation}
  \begin{aligned}
    \mathcal H_k
      &=\mathcal M(\mathcal B_{<k},G_{\leq4k}),\\
    z_k
      &\sim p_\theta(\,\cdot\mid c_k,I_0,\mathcal H_k).
  \end{aligned}
  \label{eq:framework}
\end{equation}
The current block's geometry is available before RGB generation, enabling visibility-guided memory access.

\begin{figure*}[t]
  \centering
  \includegraphics[width=\linewidth]{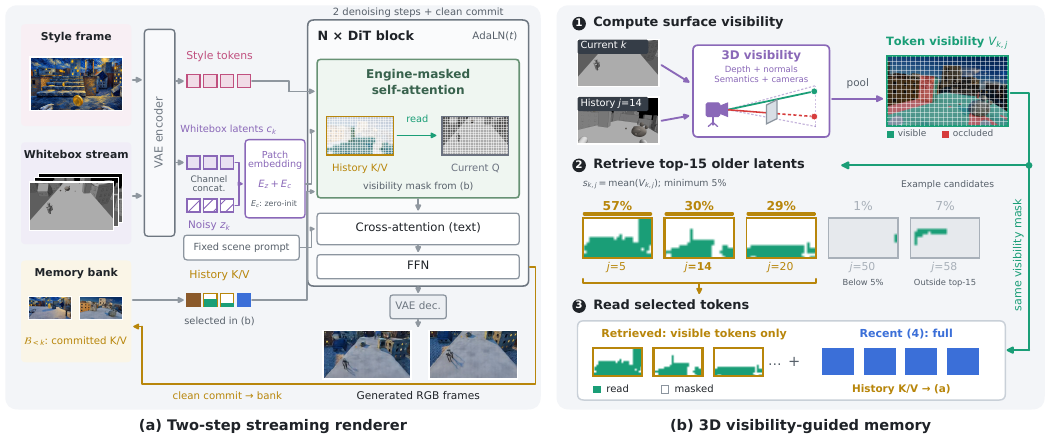}
  \caption{Renderer and 3D visibility-guided memory.
(a) A two-step causal renderer generates RGB video from whitebox observations, a style frame, and a scene prompt. Channel-concatenated RGB and whitebox latents are patch-embedded using separate projections whose outputs are summed; the whitebox projection is initialized to zero. A clean commit pass stores KV entries for future blocks.
(b) Engine geometry determines token visibility, which guides both history retrieval and attention access. Up to 15 older latents are retrieved by visible-token share, subject to a 5\% minimum. Only example candidates are shown: $j=58$ passes the minimum but falls outside the top-15. Retrieved entries expose only visible tokens, while recent and filling entries remain fully accessible. Denoising and clean commit use the same attention mask.}
  \label{fig:method}
\end{figure*}
\subsection{Agent-Guided Procedural World}
\label{sec:data:engine}

We extend the parkour course through agent-guided procedural generation, allowing players to shape upcoming challenges through natural-language requests.
Given a player instruction, dialogue history, and the current course plan, a Qwen3-VL-8B-Instruct agent~\cite{bai2025qwen3vl} produces an ordered sequence of supported parkour primitives with bounded parameters, including run-up distance, jump gap, and turning angle.
The procedural engine instantiates this plan as scene geometry and kinematic motion trajectories, then checks parameter bounds, geometric feasibility, roof support at traversal endpoints, and spatial and temporal continuity.
On failure, the agent receives the validation errors and may revise the plan once. If validation fails again, the system retains the current plan and prompts the player to revise the request.
Planning runs asynchronously with gameplay and rendering. Accepted updates affect only segments beyond those already generated or prefetched. The engine aligns each new segment with the preceding endpoint and heading and blends camera and body poses across the boundary. 
Beyond course layout, the engine maintains gameplay state, including collectible coins, falling rocks, and collapsing floors. 
We evaluate instruction following, validation success, and planning latency in \cref{sec:exp:agent}.

\subsection{Whitebox-Conditioned Streaming Renderer}
\label{sec:method:model}

\paragraph{Conditioning.}
We adapt Wan2.2-TI2V-5B~\cite{wan2025wan}, using its causal VAE to encode aligned RGB and whitebox videos.
The noisy RGB latents and corresponding whitebox latents are concatenated along the channel dimension.
Their patch embedding is implemented as the sum of the original RGB projection and an additional whitebox projection, whose weights and bias are initialized to zero.
A single style frame $I_0$ provides the initial sink latent and separate reference KV entries that remain accessible throughout generation.
At inference, Qwen-Image-2.1-Turbo~\cite{wu2025qwenimage} generates $I_0$ by editing the initial whitebox frame according to the player's style description.
The editing instructions request changes to materials, colors, and lighting while preserving the camera viewpoint, scene layout, and character pose.
The video renderer retains the backbone's text cross-attention and uses a fixed scene prompt instructing it to follow whitebox geometry and motion and match the appearance of $I_0$.
At $832{\times}480$, each four-frame generation block corresponds to one latent frame with $P=15{\times}26$ spatial tokens.

\paragraph{Training.}
We first adapt the bidirectional backbone to paired whitebox--RGB supervision.
Following Causal Forcing++~\cite{zhao2026causalforcingpp}, we then train a causal teacher, perform causal consistency distillation for few-step initialization, and apply self-forcing distribution matching~\cite{huang2025selfforcing,yin2024dmd} on self-generated history.
The adapted bidirectional renderer serves as the frozen teacher during distribution matching.
Our evaluations use the final two-step student.

\paragraph{Streaming inference.}
\label{sec:method:deploy}
Each step encodes four whitebox frames and generates an RGB latent through two denoising passes, with re-noising between them.
Our 3D visibility-guided memory assembles recent context and relevant historical KV entries within a fixed active budget of one attention sink and up to 19 history latents.
An additional zero-noise \emph{clean commit} pass writes the new KV entries to the memory bank using the same historical context and visibility mask.
Causal VAE states persist across blocks.
The live pipeline overlaps condition encoding, DiT inference with memory, and RGB decoding across three GPUs, using CUDA graphs for the fixed-shape inference path.

\subsection{3D Visibility-Guided Memory}
\label{sec:method:memory}

The engine provides the current block's geometry before its RGB frames are generated.
We use this information to retrieve relevant historical KV entries and control access to their tokens.
This training-free mechanism stores committed history in $\mathcal B_{<k}$ while limiting active attention to one sink and up to 19 history latents.
The attention context is bounded, whereas historical storage and visibility evaluation grow with rollout length.

\paragraph{3D surface visibility.}
Historical KV entries retain their image-grid indexing.
We approximate their spatial support using the last frame of each historical latent, $s=4j$, as a geometric proxy.
For a pixel $\mathbf u$ in this frame, engine depth and camera parameters recover its world point and project it into a current frame $t\in\mathcal T_k$:
\begin{equation}
  \begin{aligned}
    \mathbf X_s(\mathbf u)
      &=\operatorname{Unproject}(\mathbf u,D_s(\mathbf u),C_s),\\
    (\mathbf v_t,\hat d_t)
      &=\operatorname{Project}(\mathbf X_s(\mathbf u),C_t).
  \end{aligned}
  \label{eq:memory:projection}
\end{equation}
Let $m_{s\rightarrow t}(\mathbf u)$ indicate whether the projected point lies inside the current image, is in front of the camera, belongs to static surfaces in both views, and passes depth and normal consistency checks.
Specifically, we require
\[
  \begin{aligned}
    \left|D_t(\mathbf v_t)-\hat d_t\right|
      &\leq \max\!\left(2\,\mathrm{cm},\,0.015\,\hat d_t\right),\\
    N_s(\mathbf u)^\top N_t(\mathbf v_t)
      &>0.9,
  \end{aligned}
\]
where normals are expressed in world coordinates and target-view buffers are sampled at the nearest pixel to $\mathbf v_t$.
These checks reject geometrically inconsistent correspondences, including points occluded in the current view.

For the pixel region $\mathcal P_a$ associated with historical token $a$, we take the union of visibility across the current block and pool it to the token grid:
\begin{equation}
  V_{k,j}(a)=\mathbf 1\!\left[
    \frac{\sum_{\mathbf u\in\mathcal P_a}
    \max_{t\in\mathcal T_k}m_{4j\rightarrow t}(\mathbf u)}
    {|\mathcal P_a|}>\eta
  \right].
  \label{eq:memory:visibility}
\end{equation}
Thus, $V_{k,j}(a)$ describes whether a historical token's surface is visible during the current four-frame block.
We use $\eta=0.25$ and compute geometry at $416{\times}240$, where each token corresponds to a $16{\times}16$ pixel region.
Visibility depends only on engine geometry through frame $4k$, independently of generated RGB content.

\paragraph{Visibility-guided retrieval.}
We retain the four most recent latents in full for local continuity, including dynamic content.
For each older latent, its retrieval score is the visible-token share:
\begin{equation}
  s_{k,j}=\frac{1}{P}\sum_{a=1}^{P}V_{k,j}(a).
  \label{eq:memory:score}
\end{equation}
We retrieve up to 15 older latents with the highest scores satisfying $s_{k,j}\geq0.05$, breaking ties in favor of newer observations.
Denote this set by $\mathcal R_k$.
Unused slots are filled with the newest unselected history latents, preserving recent context during forward traversal.
The assembled cache therefore contains three types of history: recent entries and filling entries read in full, and retrieved entries subject to visibility masking.

Selected entries are ordered chronologically after the sink.
The bank stores pre-RoPE keys and their values, allowing temporal positions to be reassigned within the training range when history is assembled~\cite{worldtrace2026}.
Spatial token positions remain unchanged.

\paragraph{Visibility-controlled attention.}
Within retrieved entries, invisible historical keys receive the following additive attention bias:
\begin{equation}
  b_k(j,a)=
  \begin{cases}
    -\infty, & j\in\mathcal{R}_k\ \text{and}\ V_{k,j}(a)=0, \\
    0, & \text{otherwise}.
  \end{cases}
  \label{eq:memory:mask}
\end{equation}
This bias is applied to historical key columns and shared across all current queries.
Geometry determines which historical tokens are eligible for attention, while query-specific matching is left to the renderer's learned attention mechanism.
This design avoids imposing explicit pointwise correspondences on temporally compressed and contextualized KV features.
Recent and filling entries, the sink, current tokens, and style-reference tokens remain fully accessible.
The mask controls readability while preserving attention sequence length.

The same assembled history and mask are used during both denoising passes and clean commit, ensuring that stored representations are computed under the context used to generate them. Newly committed KV entries are appended to the bank for future retrieval.

\section{Dataset}
\label{sec:data}

\begin{figure*}[t]
  \centering
  \includegraphics[width=\linewidth]{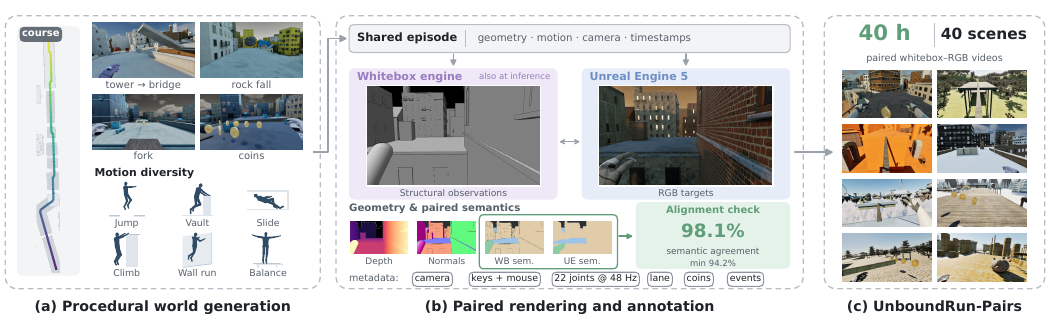}
  \caption{Construction of \emph{UnboundRun-Pairs}. (a) Procedural episodes specify course layouts, interaction events, and diverse parkour motions. (b) Synchronized replay in the whitebox engine and Unreal Engine produces pixel-aligned whitebox--RGB videos with geometric annotations for memory and evaluation. Semantic agreement is used to check cross-engine alignment. (c) The dataset contains 40\,h of paired video across 40 scenes; selected examples illustrate scene and appearance diversity.}
  \label{fig:pipeline}
\end{figure*}

To support whitebox-conditioned rendering and evaluate visual persistence, we construct \emph{UnboundRun-Pairs} through synchronized procedural replay.
The pipeline produces aligned structural observations and RGB targets, while retaining engine geometry for memory construction and evaluation (\cref{fig:pipeline}).

\paragraph{Synchronized paired rendering.}
\label{sec:data:dataset}
A procedural episode specifies scene geometry, character motion, timestamps, and cameras.
We replay the episode in both the lightweight whitebox renderer and Unreal Engine.
The Unreal player instantiates corresponding scene primitives with PBR materials and animates the character using logged joints.
Shared geometry, motion, and viewpoints yield pixel-aligned whitebox--RGB pairs.
We check alignment through semantic-label agreement between the two renderers, obtaining a mean agreement of 98.1\% and a minimum per-run agreement of 94.2\%.

\paragraph{Scene and motion variation.}
Procedural episodes cover diverse rooftop layouts and parkour moves, including jumps, vaults, slides, climbs, wall runs, and turns.
Material and lighting variations provide appearance diversity, while paired streams retain matching scene structure and motion.
The scenes span forty environment types. The recorded annotations include semantic labels, camera parameters, character joints, and interaction events.

\paragraph{Sample construction and splits.}
The full UnboundRun-Pairs collection contains 40\,h of paired whitebox--RGB video across 40 scenes.
For the reported experiments, model training and validation use a 5\,h subset covering 10 scenes.
We partition this subset by complete runs into 50 training runs (2,802 clips) and 10 validation runs (562 clips).
Parkour-Style100 uses held-out runs, while Parkour-Revisit uses separately generated trajectories; neither benchmark's trajectories are included in training.

\section{Experiments}
\label{sec:exp}

\begin{table}[t]
  \centering
  \small
  \setlength{\tabcolsep}{3pt}
  \resizebox{\columnwidth}{!}{%
  \begin{tabular}{@{}l r r r r r@{}}
    \toprule
    Task & $N$ & Follow$\uparrow$ & Valid@1$\uparrow$ & Valid@$\leq$2$\uparrow$ & Time (s)$\downarrow$ \\
    \midrule
    Action composition & 30 & 100.0 & 96.7 & 100.0 & 3.3 / 4.6 \\
    Parameter control & 30 & 90.0 & 100.0 & 100.0 & 2.7 / 3.8 \\
    Multi-turn edits & 30 & 93.3 & 100.0 & 100.0 & 2.2 / 22.2 \\
    \midrule
    Overall & 90 & 94.4 & 98.9 & 100.0 & 2.8 / 8.1 \\
    \bottomrule
  \end{tabular}}
  \caption{Agent-guided course planning on 90 requests. Follow: percentage producing a validated course satisfying all annotated request constraints. Valid@1 and Valid@$\leq$2: engine-validation success on the first attempt and within at most two attempts. Time: median / P95 end-to-end planning latency, including compilation and any correction, on a warm single-GPU worker separate from rendering, excluding model loading. All rates include failed requests.}
  \label{tab:agent}
\end{table}

\begin{table*}[t]
  \centering
  \small
  \setlength{\tabcolsep}{3.5pt}

  \resizebox{\linewidth}{!}{%
  \begin{tabular}{@{}llccccccc@{}}
    \toprule
    \multicolumn{9}{@{}l}{\emph{Rendering quality on Parkour-Style100: 100 short clips}} \\
    \midrule
    Method & Control & Causal & Denoising steps & DiT FPS$\uparrow$ &
    Warp$\downarrow$ & CSD$\uparrow$ & Imaging$\uparrow$ &
    $\delta_{1.25}\uparrow$ \\
    \midrule
    Wan2.2-VACE-Fun-A14B~\cite{jiang2025vace}
    & depth & & 50 & 0.2
    & 4.91 & 0.650 & 64.1 & 0.706 \\
    Cosmos-Transfer2.5~\cite{nvidia2025cosmostransfer}
    & depth$^\dagger$ & & 35 & 0.3
    & 6.45 & 0.489 & 51.6 & 0.645 \\
    SolarRenderer~\cite{fang2026solarrenderer}
    & whitebox & \checkmark & 4 & --$^\S$
    & \textbf{4.13} & 0.685 & 68.3 & \textbf{0.813} \\
    AlayaRenderer-Flash~\cite{lin2026alayaflash}
    & approx.\ G-buffer$^\ddagger$ & \checkmark & 4 & 42
    & 5.32 & 0.362 & \textbf{72.1} & 0.630 \\
    \ours (ours)
    & whitebox & \checkmark & 2 & 45
    & 4.46 & \textbf{0.686} & \textbf{72.1} & 0.750 \\
    \bottomrule
  \end{tabular}}

  \vspace{6pt}

  \begin{tabular*}{\linewidth}{@{\extracolsep{\fill}}lcccc@{}}
    \toprule
    \multicolumn{5}{@{}l}{\emph{Memory consistency on Parkour-Revisit: 70 revisiting routes}} \\
    \midrule
    Method &
    PSNR$\uparrow$ & LPIPS$\downarrow$ & MEt3R$\downarrow$ &
    Readable history \\
    \midrule
    Sliding window (FIFO-19)
    & 17.17 & 0.380 & 0.423 & 19.0 \\
    WorldTrace-Field~\cite{worldtrace2026}
    & 16.89 & 0.381 & 0.422 & 19.0 \\
    WorldTrace-Landmark~\cite{worldtrace2026}
    & 17.67 & 0.362 & 0.392 & 19.0 \\
    WorldKV~\cite{worldkv2026}
    & 18.70 & 0.332 & 0.370 & 11.5 \\
    Closing the Loop~\cite{closetheloop2026}
    & 18.94 & 0.329 & 0.371 & 19.0 \\
    UnboundRun (ours)
    & \textbf{19.38} & \textbf{0.314} & \textbf{0.362} & 12.5 \\
    \bottomrule
  \end{tabular*}

  \caption{Rendering quality and revisit consistency.
  Rendering results use two seeds for \ours and one for each external renderer.
  DiT FPS measures single-GPU throughput, excluding condition encoding, RGB decoding, and memory preparation; our measurement uses FIFO-19 and includes the clean commit pass.
  All memory policies are reimplemented on the same final renderer with a sink plus 19 history slots, and their results are averaged over two seeds.
  Readable history is measured in latent equivalents and does not denote total storage or attention sequence length.
  $^\dagger$Style frame used as an appearance reference only.
  $^\ddagger$Approximate G-buffers and text-specified style, without a style-image input.
  $^\S$Structural caching was disabled in the recorded run.}
  \label{tab:main}
\end{table*}

\begin{figure*}[t]
  \centering
  \includegraphics[width=\linewidth]{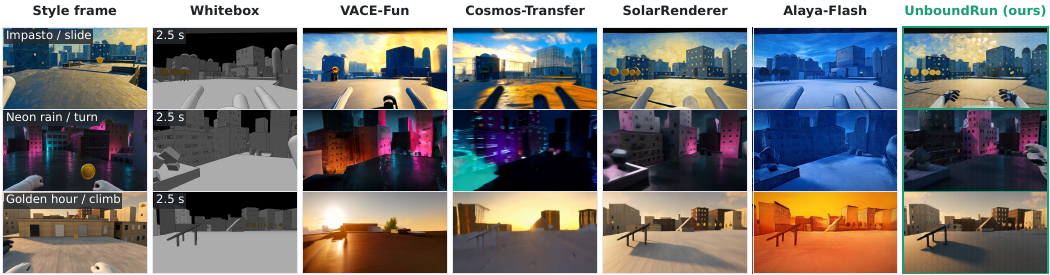}
  \caption{Rendering comparisons on three Parkour-Style100 styles at 2.5\,s with a shared field of view. The first two columns show the style reference and target whitebox view. Each method uses its benchmark input interface.}
  \label{fig:rendering}
\end{figure*}

\begin{figure*}[t]
  \centering
  \includegraphics[width=\linewidth]{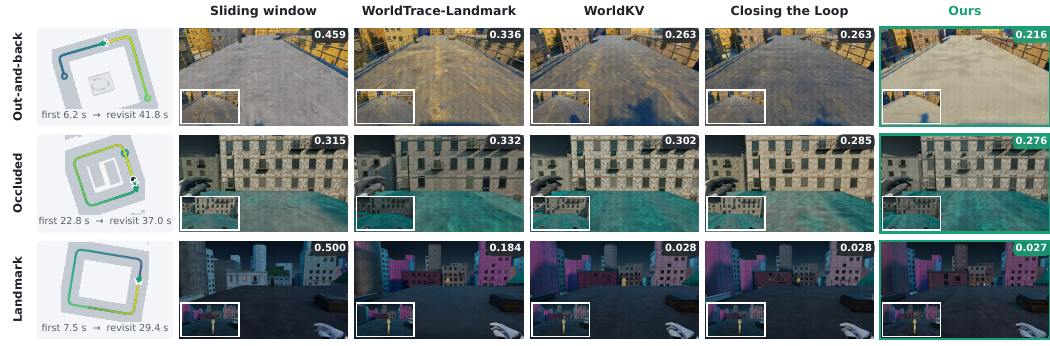}
  \caption{Revisits on Parkour-Revisit using a shared renderer. Rows show out-and-back, occluded, and distant-landmark revisits. Insets show first visits and values report aligned LPIPS. For each category, we use seed 0, the route with median improvement over FIFO-19, and the highest-overlap pair at least 10\,s apart. The landmark example uses a landmark-region pair.}
  \label{fig:memory}
\end{figure*}

We evaluate \ours in terms of rendering quality, revisit consistency, and generation efficiency. Comparisons with existing methods assess the renderer and memory mechanism, while controlled ablations examine the contribution of visibility estimation, token access, and temporal positioning.

\subsection{Experimental Setup}
\label{sec:exp:setup}

\paragraph{Benchmarks.}
\label{sec:data:bench}
We evaluate rendering quality on Parkour-Style100, containing 100 five-second clips from 10 held-out runs with five appearance styles and balanced action groups. The trajectories are excluded from training. 

\label{sec:data:revisit}
We evaluate memory on Parkour-Revisit, containing 90 engine-generated routes of 30--56\,s.
The main comparison uses 70 routes covering loops, reversals, occlusion, and distant landmarks; 20 forward routes provide controls for continuous traversal.

For agent-guided course control, we use 90 authored Chinese requests, with 30 each for action composition, parameter control, and multi-turn local edits.
Each request has a fixed engine seed and a feasible reference plan verified before testing; edit tasks additionally provide a valid starting plan and a two-message dialogue history.
We evaluate the deployed Qwen3-VL-8B-Instruct agent with greedy decoding and at most one correction following a validation failure.

\paragraph{Baselines.}
Rendering baselines include SolarRenderer's block-causal variant~\cite{fang2026solarrenderer}, depth-conditioned VACE-Fun~\cite{jiang2025vace} and Cosmos-Transfer~\cite{nvidia2025cosmostransfer}, and AlayaRenderer-Flash~\cite{lin2026alayaflash}.
Inputs come from the same engine state via method-specific interfaces.
Alaya receives approximate G-buffers with semantic colors as albedo and text-specified style, while Cosmos uses the style frame only as an appearance reference.

Memory baselines include FIFO-19, WorldTrace-Field and WorldTrace-Landmark~\cite{worldtrace2026}, WorldKV~\cite{worldkv2026}, and Closing the Loop~\cite{closetheloop2026}. All memory baselines are our reimplementations on the same final renderer, with exact engine geometry supplied where required.

\paragraph{Evaluation metrics.}
Rendering quality is measured using RAFT warping error~\cite{lai2018blind,teed2020raft}, CSD style similarity~\cite{somepalli2024csd}, VBench imaging quality~\cite{huang2024vbench}, and depth fidelity $\delta_{1.25}$~\cite{yang2024depthanythingv2}.
Revisit consistency is measured using PSNR and LPIPS~\cite{zhang2018lpips} on geometrically aligned co-visible static regions.
MEt3R~\cite{asim2025met3r} provides a complementary consistency score without using engine geometry, evaluated on up to 96 pairs per route.
Readable history is reported in latent equivalents, separately from storage and runtime.

For course control, we report instruction following (Follow), engine validation success on the first attempt (Valid@1) and within two attempts (Valid@$\leq$2), and median and P95 end-to-end planning latency.
Follow requires a validated course that satisfies all annotated constraints.
All rates include failed requests.
Timing details are given in \cref{tab:agent}.

\subsection{Comparison and Evaluation}
\label{sec:exp:main}

\paragraph{Agent-guided course control.}
\label{sec:exp:agent}
As shown in \cref{tab:agent}, 85 of 90 requests satisfy all constraints.
The first output passes validation for 89 requests; one schema failure is corrected on the second attempt.
Five compilable plans still violate instructions: two add extra actions, one misses the requested roof height, and two interpret an absolute recovery time as an increment.
Thus, engine validity does not guarantee instruction adherence.
These results assess control within the supported procedural grammar, rather than physical playability or human preference.

\paragraph{Rendering quality.}
\label{sec:exp:rendering}
\Cref{tab:main} shows that \ours achieves style fidelity comparable to that of SolarRenderer and matches AlayaRenderer-Flash in imaging quality, using two-step causal generation.
It improves on the depth-conditioned baselines across the reported quality metrics, while SolarRenderer achieves lower warping error and higher depth fidelity.
Qualitative comparisons in \cref{fig:rendering} illustrate appearance generation under the same scene geometry and viewpoints.
\Cref{fig:rendering} shows that \ours follows the reference palette while preserving the rooftop layout and obstacles.

\paragraph{Revisit consistency.}
\label{sec:exp:memory}
On Parkour-Revisit, 3D visibility-guided memory substantially improves consistency over the rolling cache and outperforms WorldKV and Closing the Loop (\cref{tab:main}).
We select the attention-bias parameters of our Closing the Loop reimplementation on 12 of the 70 revisiting routes (three per category, seed 0). Our method retains its advantage on the remaining 58 routes after excluding this tuning subset (LPIPS $-0.015$ \vs Closing the Loop). Compared with WorldKV, our method achieves better revisit consistency by using surface visibility to guide both history retrieval and token access.
\Cref{fig:memory} illustrates how recalled history helps preserve roof colors and facade appearance when previously observed surfaces return to view. On the 20 forward-control routes, our method remains close to FIFO-19, with LPIPS scores of 0.353 and 0.349, respectively.

\subsection{Ablation Studies}
\label{sec:exp:ablation}
We examine the retrieval signal, token access, and temporal positioning in \cref{tab:ablation}.
Each variant changes one design choice while keeping the renderer and remaining memory settings fixed. Occlusion-aware engine visibility provides the most effective retrieval signal among the tested alternatives, supporting geometric relevance beyond merely storing more history.
Token masking and newest-first context filling serve complementary roles: masking restricts access within retrieved entries to visible content, while filling preserves recent context when few older views qualify.
Removing the mask during clean commit causes the largest degradation among the access variants, highlighting the importance of using the same history-access policy for denoising and memory writing.
The temporal-position comparison favors keeping retrieved history within the training range.

\begin{table}[t]
  \centering
  \small
  \setlength{\tabcolsep}{3.5pt}
  \resizebox{\linewidth}{!}{%
  \begin{tabular}{@{}l cccc@{}}
    \toprule
    Variant & PSNR$\uparrow$ & LPIPS$\downarrow$ & MEt3R$\downarrow$ & Readable \\
    \midrule
    3D visibility-guided memory
    & \textbf{19.38} & \textbf{0.314} & \textbf{0.362} & 12.5 \\
    \midrule
    \multicolumn{5}{@{}l}{\textit{Retrieval signal}} \\
    \quad frustum visibility only
    & 19.07 & 0.320 & 0.368 & 13.1 \\
    \quad estimated depth, occlusion test
    & 18.97 & 0.323 & 0.369 & 11.5 \\
    \quad estimated depth, no occlusion test
    & 19.06 & 0.321 & 0.368 & 13.2 \\
    \quad random retrieval, same slots
    & 18.19 & 0.349 & 0.389 & 19.0 \\
    \multicolumn{5}{@{}l}{\textit{Token access and context filling}} \\
    \quad whole latents, no token mask
    & 19.17 & 0.319 & 0.366 & 19.0 \\
    \quad free slots left empty
    & 19.14 & 0.319 & 0.365 & 10.8 \\
    \quad no mask during clean commit
    & 17.92 & 0.341 & 0.388 & 12.5 \\
    \multicolumn{5}{@{}l}{\textit{Temporal positions}} \\
    \quad original temporal offsets
    & 19.34 & 0.318 & 0.365 & 12.5 \\
    \bottomrule
  \end{tabular}}
  \caption{Memory ablations on the 70 revisiting routes of Parkour-Revisit, averaged over two generation seeds (0 and 1). Estimated depth is obtained from generated history and aligned to engine scale; poses and semantics remain engine-provided. Readable: history visible to attention, in latent equivalents.}
  \label{tab:ablation}
\end{table}

\subsection{Efficiency and Streaming Deployment}
\label{sec:exp:efficiency}
\label{sec:exp:long}

The two-step renderer achieves 45\,FPS on a single GPU with FIFO-19 history, which has the same attention length as our memory, including denoising and clean commit but excluding condition encoding, RGB decoding, and memory preparation.
In our browser deployment, the pipeline achieves an end-to-end throughput of 40\,FPS at $832{\times}480$ on three GPUs with 3D visibility-guided memory enabled.

\section{Conclusion}
\label{sec:conclusion}
We introduced Parkour-Revisit to evaluate \emph{interactive appearance persistence} across long-horizon revisits on controlled parkour trajectories, and UnboundRun-Pairs to provide pixel-aligned whitebox--RGB supervision. Our system, \ours, combines agent-guided, engine-validated course extension with a two-step causal renderer and training-free 3D visibility-guided memory. On Parkour-Revisit, this memory reduces revisit LPIPS from 0.380 with FIFO-19 to 0.314. In interactive deployment, the full pipeline with memory enabled achieves 40\,FPS. Current limitations include memory restricted to static surfaces and historical storage that grows linearly with rollout length. Future work will explore memory for dynamic scenes and bounded historical storage.

\section*{LLM Usage Statement}
LLM-based tools, including Claude (Anthropic) and Codex (OpenAI), assisted with manuscript drafting and editing, literature search, figure preparation, and developing training, evaluation, and demonstration code.
They also helped prepare the course-control evaluation requests and check experiment logs.
Qwen3-VL-8B-Instruct serves as the course-planning agent, while Qwen-Image-2.1-Turbo generates the style-reference images used for appearance conditioning and evaluation.
Quantitative results are computed from model outputs and engine runs using the evaluation protocols described in the paper.
The authors retain responsibility for the scientific claims, experimental results, references, and final manuscript.

{
    \small
    \bibliographystyle{plainnat}
    \bibliography{main}
}

\clearpage
\maketitlesupplementary

\section{Implementation Details}
\label{sec:supp:impl}

\paragraph{Training stages and checkpoints.}
The four training stages follow the sequence in \cref{sec:method:model}.
Stage 0 adapts Wan2.2-TI2V-5B to whitebox conditioning for 10,000 updates.
Stage 1 initializes from the final Stage 0 student and trains the causal teacher for 6,000 updates.
Stage 2 initializes from the final Stage 1 model and performs 12,000 updates of causal consistency distillation.
The self-forcing distribution-matching student in Stage 3 initializes from the final Stage 2 EMA checkpoint, while its frozen bidirectional teacher and initial critic use the final Stage 0 student.
Stage 3 runs for 500 updates, using rollouts of 20 generated latent frames following one real anchor, denoising timesteps $(1000,250)$, and five critic updates per student update.
The final Stage 3 student at update 500 is used for the reported renderer and memory evaluations.

\paragraph{Streaming implementation.}
The whitebox encoder and RGB decoder retain their causal VAE states across four-frame blocks.
Two denoising passes generate each latent, and a separate zero-noise clean commit stores its KV entries.
The condition encoder, DiT worker with memory, and RGB decoder run on three GPUs with overlapping execution.
CUDA graphs are used for the fixed-shape inference path.
Training uses the paired RGB clip's first frame as the reference condition; this is distinct from the appearance-edited style references used at inference and in the appearance benchmark.

\paragraph{3D visibility-guided memory.}
We compute visibility from engine depth, world-space normals, semantic labels, and camera parameters at $416{\times}240$.
Historical geometry is represented by the last frame of each latent.
Projected correspondences use nearest-pixel sampling and require static surfaces in both views, positive depth, an in-image projection, depth agreement within $\max(2\,\mathrm{cm},0.015\hat d)$, and normal dot product greater than 0.9.
Visibility is unioned over the four current frames before pooling to the $15{\times}26$ token grid.
A token is visible when more than 25\% of its $16{\times}16$ geometry pixels pass the test.
The four most recent latents remain fully readable; up to 15 older entries are selected by visible-token share, with a minimum share of 5\% and ties resolved in favor of newer entries.
Unused slots are filled with the newest unselected history.
Retrieved entries expose only visible tokens, whereas recent and filling entries are read in full.
The same mask is used for denoising and clean commit.

The bank stores pre-RoPE keys and values, together with historical geometry.
Selected entries are ordered chronologically and assigned temporal positions within the training range; spatial token positions are unchanged.
The active attention budget is one sink plus at most 19 history latents.
Additive masking changes readable tokens without shortening the attention sequence.
This bounds active attention, but does not bound the stored bank or the amount of historical geometry examined: both grow with rollout length in the evaluated implementation.

\paragraph{Memory-baseline implementation.}
All memory baselines use the same final renderer, engine cameras, and sink-plus-19 history-slot budget as our method.
The following settings describe our reimplementations in this shared renderer.
FIFO-19 keeps the 19 newest history latents.
WorldKV and both WorldTrace variants reserve four recent latents and 15 older-history slots; Closing the Loop reserves 16 recent latents and one three-latent retrieved chunk.
Stored keys are unrotated, and assembled slots receive in-range temporal positions.

\emph{WorldKV.}
Older history is partitioned into fixed chunks of three consecutive latents; a chunk is eligible once all its entries leave the recent window.
Retrieval uses the first latent's camera, scoring squared translation distance plus geodesic rotation angle, each normalized by its maximum among candidates.
The nearest chunks are selected, with ties favoring newer chunks.
For each layer, the first latent of a chunk remains fully readable.
Tokens in the other two latents are ranked by mean cosine similarity to the first latent's keys, with heads concatenated, and the least-similar quarter of these tokens remains readable.
Compression is implemented by additive attention masks in both denoising and clean commit.
Five chunks occupy the 15 older-history slots, yielding $4+5(1+2/4)=11.5$ readable latent equivalents when full.
Thus, this comparison matches temporal slots rather than maximizing the number of compressed chunks under a token-only budget.
Before five chunks are available, unused slots receive the newest unselected whole latents.

\emph{WorldTrace-Field.}
At each step, history outside the recent window is split into up to 15 contiguous groups of near-equal size.
Each summary stores the per-spatial-token mean of its group's pre-RoPE keys and values, recomputed from the original entries and ordered from oldest to newest.

\emph{WorldTrace-Landmark.}
When a latent leaves the recent window, its key change is one minus the cosine similarity to its predecessor, computed on token-averaged raw keys and averaged across layers.
Our implementation selects a landmark when this change exceeds the 90th percentile of changes observed so far; during the first eight changes it selects every fourth latent.
It retains the 15 newest landmarks.
If fewer landmarks exist, remaining slots repeat the oldest landmark, subject to the number of available temporal positions.

\emph{Closing the Loop.}
The retrieved chunk is placed immediately before the 16 recent entries.
Eligible chunks are the fixed groups 1--3, 4--6, and so on, entirely older than the recent window.
The camera of the middle latent represents each chunk.
Retrieval minimizes $\lVert c_j-c_k\rVert/E+0.5(1-v_j^\top v_k)$, where $c$ and $v$ are camera center and unit viewing direction.
In this offline benchmark, $E$ is the diagonal of the full route's camera bounding box.
Candidates require normalized translation distance at most 0.3 and viewing-angle difference at most $60^\circ$.
If none qualifies, all 19 slots hold recent history.
For a retrieved latent, current query-token centers are lifted using engine depth and projected into its camera.
Its key logits receive a Gaussian bias $-\lambda\lVert u-u_s\rVert^2/(2\sigma^2)$ in token-grid coordinates.
Queries on sky, outside the source view, or occluded under a source-depth test with 5\% tolerance receive no bias.
The bias applies during denoising and clean commit.
We choose $(\sigma,\lambda)=(4,1)$ from $\{(2,0),(1,1),(2,1),(4,1),(2,4)\}$ on 12 of the 70 revisiting routes (three per category, generation seed 0).
Results excluding these 12 routes are reported in \cref{sec:supp:results}.

\paragraph{Ablation construction.}
For the no-occlusion variant in \cref{tab:ablation}, a static historical point counts as visible when its projection is inside the current camera frustum; depth and normal agreement are omitted.
The estimated-depth variants run Depth Anything V2 (Large) on generated history, fitting its disparity to engine disparity on static pixels by per-frame affine least squares.
Engine cameras and semantic labels remain available, so this tests estimated per-pixel depth with engine scale rather than fully estimated geometry.
Historical static points form a growing point cloud at $208{\times}120$.
Since the current RGB block is not yet generated, its occluding depth is obtained by rendering this cloud into the current cameras.
The occlusion variant uses relative depth tolerance 0.4 without a normal test; the other variant omits this depth test.
The no-commit-mask variant removes visibility masking only from clean commit.
For original temporal offsets, history latent $j$ is rotated to $\tau-(k-j)$, including negative positions for sufficiently old history, rather than to its assembled slot position.

\section{Agent Evaluation Protocol}
\label{sec:supp:agent}

\paragraph{Tasks.}
The 90 authored Chinese requests in \cref{tab:agent} are divided equally into three categories.
\emph{Action composition} specifies move types, counts, and order, such as a platform jump followed by a slide.
\emph{Parameter control} additionally specifies numerical constraints, such as three consecutive platform jumps with 3\,m gaps.
\emph{Multi-turn local edits} modifies a specified action in an existing plan while preserving unrelated parameters, such as changing only the second jump's gap to 2\,m.
The set covers all ten supported moves: running, platform jumping, long jumping, vaulting, sliding, climbing, wall running, balancing, and left and right turns.
Each request has a fixed engine seed, machine-checkable constraints, and an evaluator-only reference plan whose compilation is verified before model trials.
Reference plans establish feasibility without requiring exact agreement on unspecified parameters.
Edit tasks provide an authored valid starting plan and a two-message user--assistant history; the setup turn is not a separate model trial.
The requests, seeds, scoring predicates, and decoding settings are fixed before testing.

\paragraph{Agent and correction budget.}
We evaluate the deployed Qwen3-VL-8B-Instruct policy with greedy decoding and a maximum of 2,200 generated tokens per call.
Inputs contain player text, dialogue history, and the current plan; no images are supplied.
The same plan compiler and publishing logic are used as in the game backend, with evaluation outputs isolated from live sessions.
A format, operation, or engine-validation failure permits one correction using the actual backend error, for at most two model calls per request.
The first valid plan ends the procedure.
Semantically incorrect but compilable plans receive no extra attempt or feedback from the reference predicates.
Edits are applied through a target action identifier and a whitelist of parameter changes, so preservation of non-target parameters is enforced by the system operation rather than attributed to the language model alone.

\paragraph{Scoring and latency.}
Follow requires a validated course satisfying every annotated constraint and execution check; a request fails if any check fails.
Valid@1 measures validation on the first attempt, and Valid@$\leq$2 is cumulative validation success within the two-call budget, not a conditional correction rate.
All rates use all requests as the denominator.
Checks inspect both the emitted plan and native motion and roof geometry, including action order and count, roof-edge gap widths, signed turn angles, roof dimensions, run-up distance, recovery duration, and timing metadata where specified.
Distance and angle comparisons use an absolute tolerance of $10^{-3}$ in the corresponding units; recovery timing permits one 48\,Hz simulation frame.
Latency is wall-clock time from invoking the chat policy to its response or final rejection, including model calls, compilation, and persistence, with failed requests retained.
Reference-plan verification, fixture setup, independent scoring, worker startup, and model loading are excluded.
Timing uses a warm single-GPU worker separate from the rendering pipeline.

\paragraph{Results and scope.}
The run uses 91 model calls for 90 requests, with one initial schema failure corrected on the second attempt.
The overall Follow rate is 85/90 (94.4\%; Wilson 95\% interval: 87.6--97.6\%).
All five semantic failures remain in the reported scores: two plans add actions, one leaves the initial roof height at 10\,m instead of 9\,m, and two set recovery to 1.4\,s instead of 1\,s by treating an absolute setting as an increment.
One repaired case does not establish a general advantage from correction.
These checks assess instruction control and kinematic execution within the supported procedural grammar, not collision-free physical traversal, visual fidelity, human enjoyment, or skill improvement.
Preserving non-target plan parameters also does not imply that every subsequent world coordinate or background surface remains unchanged.

\section{Dataset and Benchmark Details}
\label{sec:supp:data}

\begin{table}[t]
  \centering
  \small
  \setlength{\tabcolsep}{4pt}
  \begin{tabular*}{\columnwidth}{@{}l@{\extracolsep{\fill}}r@{}}
    \toprule
    Scenes / appearances & 10 / 7 \\
    Training runs / validation runs & 50 / 10 \\
    Training clips / validation clips & 2,802 / 562 \\
    Frames per training-cache clip & 81 \\
    Sampling rate & 16\,fps \\
    Cached RGB / whitebox resolution & $832{\times}480$ \\
    \bottomrule
  \end{tabular*}
  \caption{The 5\,h subset of UnboundRun-Pairs used for training and validation in this paper. Clips from a complete run belong to only one split. Resolution refers to the training cache.}
  \label{tab:dataset}
\end{table}

\begin{table*}[t]
  \centering
  \small
  \setlength{\tabcolsep}{7pt}
  \begin{tabular*}{\textwidth}{@{}l@{\extracolsep{\fill}}rrrrrr@{}}
    \toprule
    Method & Loop & Out-and-back & Occluded & Landmark & Revisiting & Forward \\
    Routes & 20 & 20 & 20 & 10 & 70 & 20 \\
    \midrule
    FIFO-19 & 0.356 & 0.399 & 0.399 & 0.351 & 0.380 & \textbf{0.349} \\
    WorldTrace-Field & 0.356 & 0.404 & 0.396 & 0.352 & 0.381 & 0.372 \\
    WorldTrace-Landmark & 0.320 & 0.401 & 0.395 & 0.304 & 0.362 & 0.374 \\
    WorldKV & 0.266 & 0.377 & 0.389 & 0.257 & 0.332 & 0.360 \\
    Closing the Loop & 0.270 & 0.381 & 0.371 & 0.258 & 0.329 & 0.351 \\
    \ours (ours) & \textbf{0.247} & \textbf{0.369} & \textbf{0.359} & \textbf{0.244} & \textbf{0.314} & 0.353 \\
    \bottomrule
  \end{tabular*}
  \caption{Per-category aligned LPIPS ($\downarrow$) on \revisit, averaged over generation seeds 0 and 1. Revisiting aggregates the first four categories with equal weight per route and reproduces the main comparison. Forward routes are a separate control and are excluded from Revisiting. Bold denotes the lowest value in each column.}
  \label{tab:supp_categories}
\end{table*}

\paragraph{Training subset.}
\Cref{tab:dataset} summarizes the training and validation subset.
Splitting is performed at run level, with one validation run per scene and a fixed split seed of 0.
The seven recorded appearances are default, autumn, golden, night, overcast, palette, and snow.
Paired RGB and whitebox frames receive the same bicubic resize and center crop before VAE encoding.
The reference condition is the cropped RGB first frame, encoded separately.
The cache reads the recorded JPEG frames directly without an intermediate MP4 recompression.

\paragraph{\bench.}
The benchmark contains 100 five-second clips sampled at 16\,fps from the ten held-out runs; none of these source runs occurs in the training split.
The five requested styles---impasto oil, neon rain, underwater, snow, and golden---have 20 clips each.
The six action groups contain 17 turning, 17 jumping, 17 sliding, 17 vaulting/climbing, 16 wall-running, and 16 balancing/dropping clips.
These counts balance the requested styles and action groups without treating every style--action combination as a separate benchmark.

\paragraph{\revisit.}
The 90 separately generated routes comprise 20 loops (48\,s), 20 out-and-back routes (45\,s), 20 occluded revisits (45\,s), ten distant-landmark routes (56\,s), and 20 forward controls (30\,s).
The first four categories form the 70-route main memory comparison; forward controls are reported separately.
Each of the five appearance styles occurs on 18 routes.
Geometry is recorded at $416{\times}240$ and 16\,fps.
Ordinary revisit-pair construction considers target frames every two frames, starting at frame 76.
For each target, candidate source frames are sampled every four frames and must precede it by at least 76 frames (4.75\,s).
The source with the greatest static-surface overlap is selected when overlap is at least 30\%.
Landmark routes additionally provide landmark-specific pairs.
The same cached pairs and correspondence masks are used for every memory policy.

\section{Metric Details}
\label{sec:supp:metric}

\paragraph{Rendering alignment.}
Short-clip evaluation uses a common 8\,fps timeline: every second frame for 16\,fps outputs and every third frame for SolarRenderer's 24\,fps outputs.
Method-specific spatial resampling aligns outputs to the common $832{\times}480$ canvas.
Warp and CSD exclude the top and bottom eight rows, giving a $832{\times}464$ comparison region.
VBench and depth evaluation use the shared field of view after excluding four rows at each boundary, giving $832{\times}472$ input videos.

\paragraph{Warping error.}
RAFT-large estimates flow in both directions between adjacent evaluated frames, using 12 flow updates.
Let $f$ be target-to-source flow and $b$ the reverse flow sampled at the corresponding source location.
A pixel is retained when $\lVert f+b\rVert^2\leq0.01(\lVert f\rVert^2+\lVert b\rVert^2)+0.5$.
We bilinearly warp the source RGB frame and average squared RGB residuals in $[0,1]$ over retained pixels and channels, then over the 39 adjacent frame pairs.
The reported Warp value is this mean multiplied by $10^3$.

\paragraph{Appearance and imaging quality.}
CSD uses the ViT-L/14 style head with short-side resize to 224 pixels and center cropping.
We compute cosine similarity between normalized style embeddings of each generated frame and the reference image, excluding the first generated frame from the clip average.
VBench imaging quality is computed on the temporally and spatially aligned videos using its imaging-quality evaluator.

\paragraph{Depth fidelity.}
Depth Anything V2 (Large) predicts relative disparity from the generated RGB frames.
For each evaluated frame, an affine least-squares fit aligns predicted disparity to inverse engine depth on valid static pixels.
After conversion to depth, $\delta_{1.25}$ is the fraction satisfying $\max(\hat D/D,D/\hat D)<1.25$.
Frame scores are averaged within each clip.
This measures structural depth agreement after per-frame scale and shift alignment, rather than absolute metric-depth prediction.

\paragraph{Geometrically aligned PSNR and LPIPS.}
For each cached revisit pair, engine geometry projects co-visible static surfaces between the source and target views.
The correspondence mask is eroded with a $3{\times}3$ kernel to reduce boundary sensitivity, and pairs with fewer than 100 valid pixels are discarded.
Generated images are compared on the $416{\times}240$ geometry grid with the top and bottom two rows excluded.
The source RGB image is bilinearly warped into the target view.
PSNR uses mean squared RGB error over the valid mask.
For LPIPS, pixels outside the mask in the warped source are replaced by target pixels before applying the spatial AlexNet LPIPS network to inputs in $[-1,1]$; the resulting spatial map is averaged only inside the mask.

\paragraph{MEt3R.}
Each route uses a fixed, route-seeded sample of up to 64 ordinary pairs and 32 landmark pairs, shared across methods.
Frames are resized to $448{\times}256$.
MEt3R uses its MASt3R geometry backbone and DINO/FeatUp features to score the pair without engine geometry in the score computation.
The input pairs still come from the common benchmark pair-selection protocol.
Pairs whose estimated overlap is below 5\% are excluded from this metric.

\paragraph{Aggregation and readable history.}
For the main memory comparison, pair scores are averaged within each route and generation seed; the two seed scores are then averaged for each route, followed by an equal-weight average across routes.
Route-bootstrap intervals resample routes 10,000 times with a fixed random seed of 0.
The combined revisiting result weights the 70 routes equally, rather than weighting the four categories equally.
Readable history is the number of accessible historical tokens divided by $P=390$, excluding the sink, current latent, and separate style-reference entries.
It is reported separately from physical cache slots, total bank storage, and runtime.
In particular, an additive mask can reduce readable history while leaving attention sequence length unchanged.

\section{Additional Revisit Results}
\label{sec:supp:results}

\begin{table}[t]
  \centering
  \small
  \setlength{\tabcolsep}{4pt}
  \begin{tabular*}{\columnwidth}{@{}l@{\extracolsep{\fill}}r@{}}
    \toprule
    Component & ms / four-frame block \\
    \midrule
    Whitebox VAE encoding & 26.8 \\
    Engine-derived visibility & 1.5 \\
    History selection & 0.1 \\
    History and mask assembly & 1.5 \\
    DiT: two denoising passes + commit & 96.5 \\
    KV bank write & 0.6 \\
    RGB VAE decoding & 84.0 \\
    \midrule
    Three-GPU throughput & 39.7\,FPS \\
    \bottomrule
  \end{tabular*}
  \caption{Generation-compute profiling at $832{\times}480$ with 3D visibility-guided memory, averaged over two repetitions of a recorded 45\,s occluded-revisit route. Visibility is recomputed during inference. Encoder, DiT/memory, and decoder stages overlap across three GPUs, so component times should not be summed to infer throughput.}
  \label{tab:supp_runtime}
\end{table}

\Cref{tab:supp_categories} breaks down the main memory comparison by route category.
3D visibility-guided memory has the lowest aligned LPIPS in all four revisiting categories.
FIFO-19 remains best on the forward controls, where our LPIPS is 0.353 versus 0.349 for FIFO-19.
Thus, the benefit is concentrated on revisiting previously seen surfaces rather than uniform improvement on every traversal type.
Excluding the 12 routes used to tune Closing the Loop leaves 58 revisiting routes: LPIPS is 0.314 for our method and 0.329 for Closing the Loop, a difference of $-0.015$.
These results are computed from the same stored runs as the main comparison.

\section{Inference Runtime}
\label{sec:supp:efficiency}

\Cref{tab:supp_runtime} complements the browser deployment result in the main text with a component profile on recorded engine inputs.
The timed pipeline includes online visibility, retrieval and mask assembly, whitebox encoding, both denoising passes, clean commit, bank writes, and RGB decoding. The two repetitions achieve 39.76 and 39.66\,FPS, consistent with approximately 40\,FPS generation throughput under this measurement boundary.

The optimized implementation batches historical visibility tests on the GPU and uses preallocated assembly buffers.
Against the reference implementation, its visibility masks have zero differing bits over 596 tested blocks from three recorded routes spanning loops, occluded revisits, and landmarks.
On the profiled route, all 180 generated RGB blocks are identical between implementations in each of the two repetitions.

\end{document}